\documentclass[letterpaper]{article} 
\usepackage{aaai2027}  
\usepackage[hyphens]{url}  
\usepackage{graphicx} 
\usepackage{natbib}  
\usepackage{caption} 
\usepackage{amsmath}
\usepackage{amssymb}
\usepackage{booktabs}
\usepackage{makecell}
\usepackage{colortbl} 
\definecolor{oursblue}{RGB}{220,238,250}

\title{StateVLA: Persistent 3D State Learning for Geometry-Grounded Vision-Language-Action Models}
\author{
    Wenhao Li\textsuperscript{\rm 1,\rm 2},
    Changfeng Sun\textsuperscript{\rm 3},
    Yuhao Wei\textsuperscript{\rm 2,\rm 4},
    Liang Han\textsuperscript{\rm 3}\corresponding,
    Yilong Yin\textsuperscript{\rm 1,\rm 5},
    Liqiang Nie\textsuperscript{\rm 3}
}
\affiliations{
    \textsuperscript{\rm 1}School of Software, Shandong University\quad
    \textsuperscript{\rm 2}Shenzhen Loop Area Institute\\
    \textsuperscript{\rm 3}School of Computer Science and Technology, Harbin Institute of Technology (Shenzhen)\\
    \textsuperscript{\rm 4}Xidian University\quad
    \textsuperscript{\rm 5}Shandong Key Laboratory of Static Traffic Large Model
}

\begin{document}

\maketitle

\begin{abstract}
Recent advances in Vision-Language-Action (VLA) models have enabled robotic agents to integrate multimodal understanding with precise action execution. However, existing 3D VLA models rarely preserve metric geometry throughout policy inference. Point clouds serve mainly to render multi-view images, after which reasoning proceeds over RGB tokens, leaving a geometry bottleneck between 3D perception and action prediction. We propose StateVLA, a geometry-grounded VLA model that bridges this gap with a persistent 3D state interface. From calibrated multi-view RGB-D observations, StateVLA lifts vision-language features onto a fused point cloud and enriches them with hierarchical geometric structure. Semantics therefore remain attached to their metric supports. Since task identity and scene geometry transform differently under camera and object motion, this state is factorized into camera-invariant task tokens and an $\mathrm{SE}(3)$-equivariant geometric field, enabling robust task identification and transformation-consistent action grounding. A coarse-to-fine point-action decoder then grounds the target in the global metric workspace and refines the end-effector pose from waypoint-centered geometry. As a result, \textit{where} to act and \textit{how} to act follow from a single geometric representation rather than from image-plane projection. StateVLA establishes new state-of-the-art success rates across three benchmarks and real-robot deployment, improving robustness to viewpoint changes and generalization to unseen tasks.
Code is available at \url{https://github.com/peacelwh/StateVLA}.
\end{abstract}

\section{Introduction} 
\label{sec:intro}
Pretrained vision-language models (VLMs)~\cite{radford2021learning,zhai2023sigmoid,oquab2024dinov2,liu2023llava,chen2024internvl,beyer2024paligemma,bai2025qwen25vl,li2025vtfsl,li2026dvla,zhou2026gtr,liang2026diagnosing} have become a powerful foundation for general-purpose robot policies, benefiting from large-scale image--text pretraining and broad semantic generalization~\citep[cf.][]{li2024knn,sun2025pathology,li2026semmsa,liang2026multimodal,pu2026f}. Vision-language-action (VLA) models~\cite{brohan2022rt1,brohan2023rt2,octo2024,kim2024openvla,black2024pi0,physicalintelligence2025pi05} extend these representations to embodied control~\cite{chi2023diffusion,zhao2023act,lee2024vqbet}, demonstrating strong performance in language-conditioned manipulation, cross-task transfer, and open-world generalization. Yet semantic competence alone is insufficient for precise manipulation. Successful execution requires grounding task-relevant affordances in metric scene structure: the policy must determine not only which interaction is appropriate, but also where contact should occur and how the end effector should approach it. Errors in this geometric grounding can invalidate an otherwise correct high-level decision, particularly in tasks with tight spatial constraints or limited collision margins, such as insertion, alignment, and stacking.

Explicit 3D representations have therefore become increasingly important in robot learning. Voxel-based approaches, such as C2F-ARM~\cite{james2022coarse} and PerAct~\cite{shridhar2022peract}, predict actions over discretized workspaces. Point-based methods~\cite{chen2023polarnet,gervet2023act3d,ze2023gnfactor} instead retain the observed scene as explicit geometric support for manipulation. Recent 3D-aware foundation policies~\cite{zhen2024_3dvla,huang2024embodied,li2026pointvla,qu2025spatialvla} further integrate pretrained visual representations with metric 3D structure. A complementary and promising direction~\cite{goyal2023rvt,goyal2024rvt2,li2025bridgevla} reconstructs point clouds and renders them as multi-view orthographic RGB images, allowing pretrained vision-language models to process RGB-D observations through familiar image inputs. These approaches demonstrate the value of combining pretrained visual semantics with 3D scene information, achieving strong performance across multi-task manipulation benchmarks.

\begin{figure*}[t]
    \centering
    \includegraphics[width=0.90\textwidth,height=229.7861bp]{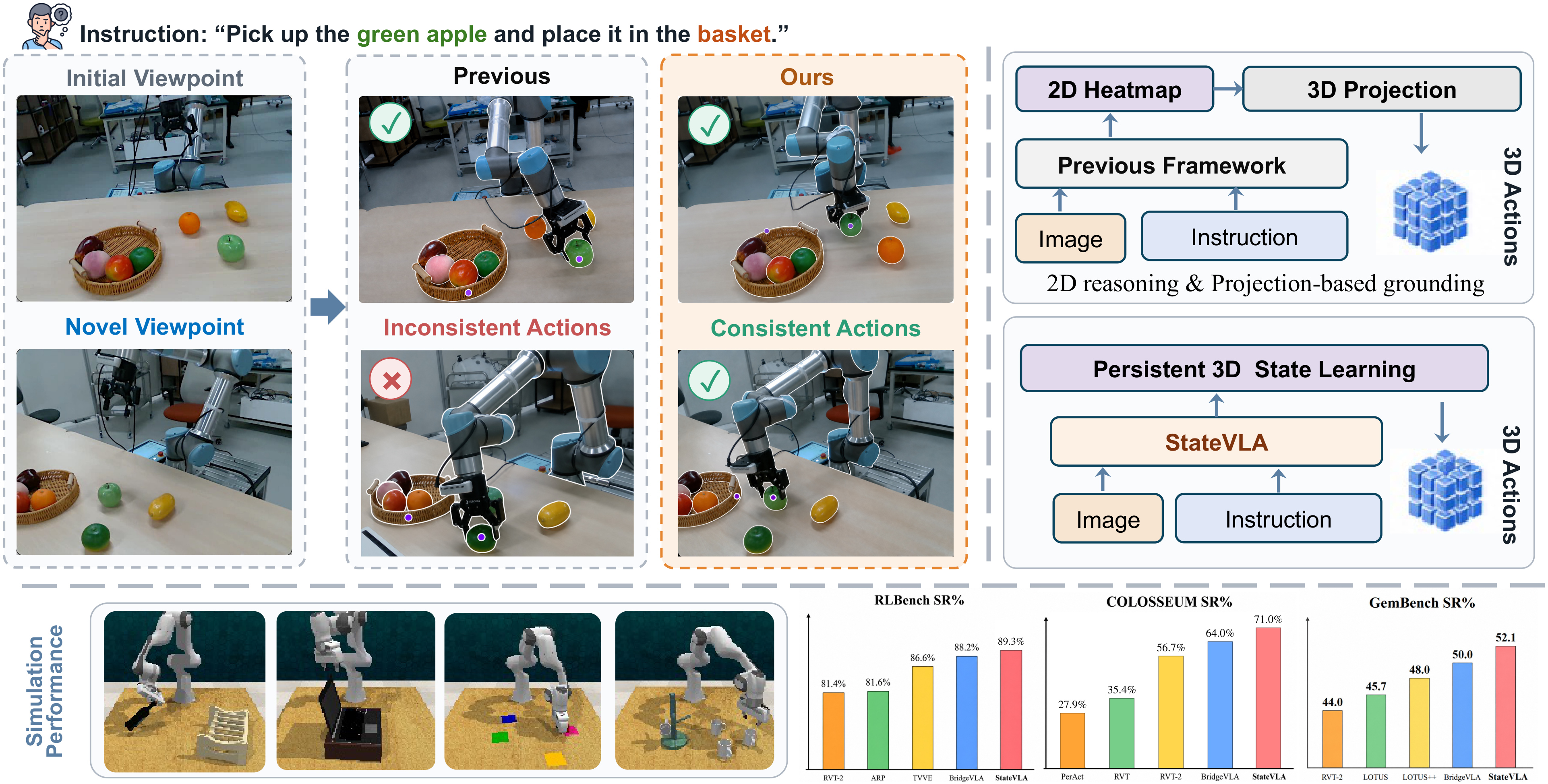}
    \caption{
\textbf{Comparison between prior 3D VLAs and the proposed StateVLA.} When the same physical task is viewed from a novel viewpoint, re-rendering-based VLAs may produce inconsistent actions due to their reliance on multi-view image rendering and subsequent 2D reasoning, whereas StateVLA maintains viewpoint-consistent behavior \textbf{(left)}. StateVLA instead preserves a persistent 3D state and predicts actions directly in the metric workspace \textbf{(right)}. StateVLA also achieves state-of-the-art success rates on simulation benchmarks of RLBench, COLOSSEUM, and GemBench \textbf{(bottom)}.
}
    \label{fig1}
\end{figure*}

Despite this progress, re-rendering-based VLAs still perform policy reasoning primarily over image-plane tokens, as illustrated in Figure~\ref{fig1}. The point cloud is used to render the input views and back-project the final action predictions. However, it is not retained as a queryable state during policy inference. Once the scene is converted into images, the policy loses direct access to the metric relationships encoded in the original 3D observation. Camera view shifts easily change projected locations, visibility, and occlusion patterns even when the underlying scene and task remain unchanged. The policy consequently produce different representations and actions for the same physical state, leading to manipulation failures. We refer to the absence of a persistent geometric state between 3D perception and action prediction as the \emph{geometry bottleneck}. Overcoming this bottleneck is essential for VLA policies that remain consistent across viewpoints while retaining the metric precision for physical interaction.

To address this limitation, we propose \textbf{StateVLA}, a geometry-grounded VLA framework that keeps metric geometry persistent from perception through action prediction. From calibrated multi-view RGB-D observations, StateVLA lifts features encoded by a pretrained VLM onto a fused point cloud. This construction keeps vision-language semantics anchored to their metric supports, rather than reducing geometry to a temporary input for view rendering. StateVLA then applies transformation-structured state learning to account for how task information and scene geometry respond differently to camera and object motion. Specifically, it factorizes the persistent point representation into camera-invariant task tokens and an $\mathrm{SE}(3)$-equivariant geometric field. The task tokens identify the intended interaction and remain stable across viewpoints. In contrast, the geometric field retains the spatial structure needed for action and transforms consistently with the scene. Accordingly, task semantics remain invariant to viewpoint, whereas action-relevant geometry must transform consistently with the physical scene.

StateVLA further employs a coarse-to-fine point-action decoder that reasons directly over this factorized state. Language-conditioned queries first extract the spatial context relevant to the instruction. At the coarse stage, the decoder combines this task context with global geometry to ground the action in the metric workspace. The fine stage examines the geometry around the selected waypoint to refine the end-effector pose. This division allows global semantic context to determine \textbf{\emph{where}} the robot should act, while local geometric structure determines \textbf{\emph{how}} the interaction should be executed. Both stages operate on the same persistent 3D state, keeping action prediction directly connected to metric scene geometry. As summarized in Figure~\ref{fig1}, experiments on RLBench~\cite{james2020rlbench}, COLOSSEUM~\cite{pumacay2024colosseum}, and GemBench~\cite{garcia2025gembench} show that StateVLA establishes new state-of-the-art performance, with an average success-rate gain of 3.4 percentage points over BridgeVLA. Real-robot evaluations further demonstrate its effectiveness in cluttered and geometrically challenging environments.

Overall, our contributions are summarized as follows:
\begin{itemize}
    \item A persistent 3D state interface is proposed to keep metric geometry directly accessible from calibrated multi-view RGB-D sensing through action prediction, addressing the geometry bottleneck in existing 3D VLA models.

    \item A transformation-structured learning scheme is developed to separate camera-invariant task semantics from an $\mathrm{SE}(3)$-equivariant geometric field, enabling robust task identification and transformation-consistent action grounding under camera and scene transformations.

    \item A coarse-to-fine point-action decoder is introduced to ground targets in the global metric workspace and refine end-effector poses from local geometry, achieving state-of-the-art results across three simulation benchmarks and robust real-world performance.
\end{itemize}
\section{Related Work}
\label{sec:related}

\textbf{Vision-Language-Action Models.}
Large and heterogeneous manipulation datasets have enabled increasingly general robot policies~\cite{openx2023,droid2024,rh20t2023,bridgedatav2_2023}. Vision--language--action (VLA) models build on this progress by adapting pretrained vision--language models to embodied control, allowing semantic knowledge to transfer across diverse manipulation settings~\cite{brohan2022rt1,brohan2023rt2,octo2024,kim2024openvla,black2024pi0,physicalintelligence2025pi05}. Representative methods such as RT-1, RT-2, and OpenVLA formulate control as action-token prediction~\cite{brohan2022rt1,brohan2023rt2,kim2024openvla}, while other architectures adopt continuous or temporally structured action decoders~\cite{octo2024,chi2023diffusion,black2024pi0,physicalintelligence2025pi05,zhao2023act,lee2024vqbet}. Despite their different action formulations, many VLAs organize perceptual information primarily around image tokens. Metric geometry must consequently be learned implicitly from behavior supervision or introduced as auxiliary input. StateVLA addresses a complementary representation question: how pretrained semantic features can remain attached to explicit metric geometry throughout policy inference.

\textbf{3D Representations for Robotic Manipulation.}
Existing 3D manipulation policies broadly follow two representation strategies. One family discretizes the robot workspace and predicts actions through spatial classification, as exemplified by C2F-ARM and PerAct~\cite{james2022coarse,shridhar2022peract}. Another preserves more direct geometric support and grounds targets or trajectories in continuous 3D representations~\cite{chen2023polarnet,gervet2023act3d,ze2023gnfactor,ke2024diffuseractor}. Recent 3D-aware foundation policies further transfer pretrained visual semantics into spatially structured representations, strengthening task generalization while retaining access to scene geometry~\cite{zhen2024_3dvla,jia2025lift3d,li2026pointvla,chen2026pointact,qu2025spatialvla}. A complementary direction reconstructs point clouds but renders them as multi-view images for compatibility with pretrained image backbones. RVT, RVT-2, and BridgeVLA follow this design, predicting actions in the rendered views and recovering their 3D locations through back-projection~\cite{goyal2023rvt,goyal2024rvt2,li2025bridgevla}. Although point clouds appear in these pipelines, policy reasoning still proceeds mainly over image-plane representations. StateVLA instead retains a point-supported metric state and exposes it directly to task reasoning and coarse-to-fine prediction.

\textbf{Viewpoint Invariance and Geometric Equivariance.}
Multi-view representation learning encourages semantic features to remain stable when the observation changes, as demonstrated by time-contrastive learning across synchronized viewpoints~\cite{sermanet2018tcn}. Geometric manipulation methods pursue a complementary objective by requiring representations and predicted poses to transform consistently with the physical scene. Neural Descriptor Fields, for example, recover manipulation poses by aligning continuous 3D descriptors under rigid transformations~\cite{simeonov2022ndf}. These properties serve distinct roles in language-conditioned manipulation. Task semantics should remain invariant to viewpoint, whereas action-relevant geometry must be equivariant to scene transformations. StateVLA assigns these roles to separate but coupled state components: camera-invariant task tokens preserve the intended interaction, while an $\mathrm{SE}(3)$-equivariant geometric field supports transformation-consistent action grounding.
\begin{figure*}[t]
    \centering
    \includegraphics[width=0.76\textwidth,height=192.5952bp]{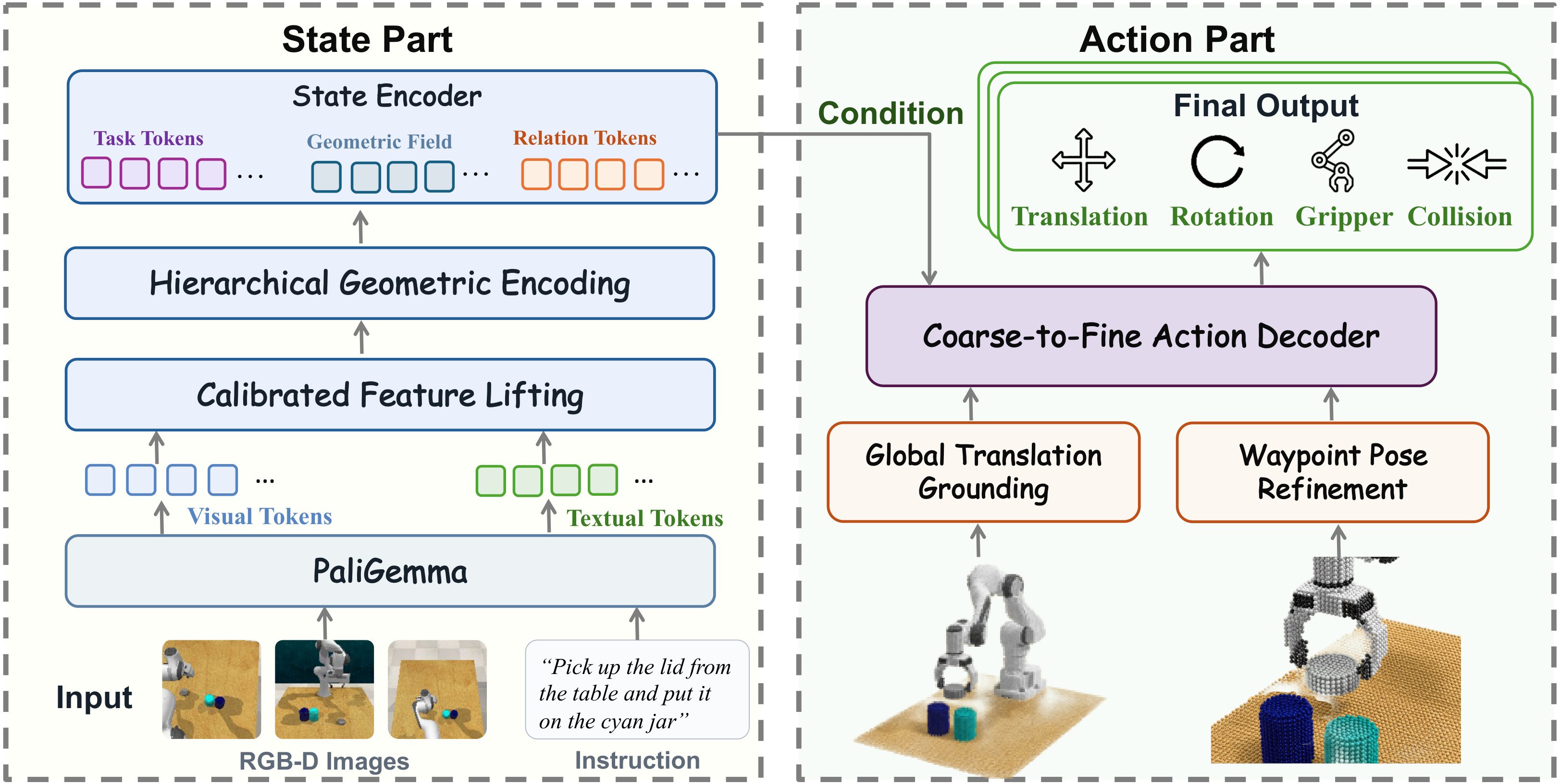}
    \caption{\textbf{Architecture of StateVLA.}
    Given calibrated multi-view RGB-D observations and a language instruction,
    StateVLA lifts pretrained visual features onto a fused point cloud and
    encodes the result as a persistent 3D state. The state is factorized into
    camera-invariant task tokens and an $\mathrm{SE}(3)$-equivariant geometric
    field; language-conditioned relation tokens are subsequently read from
    these two components. A coarse-to-fine decoder grounds the action in the
    global 3D workspace and refines the end-effector pose from
    waypoint-centered geometry.}
    \label{fig:framework}
\end{figure*}

\section{Method}
\label{sec:method}

\textbf{VLA Setup and Transformation Semantics.}
A VLA policy $\pi_\theta$ maps an observation $o$ and a language instruction
$l$ to the next keyframe action
\begin{equation}
    \pi_\theta:(o,l)\mapsto
    a=(\mathbf{x},\mathbf{R},g,c),
    \label{eq:vla_setup}
\end{equation}
where $\mathbf{x}\in\mathbb{R}^3$ and
$\mathbf{R}\in\mathrm{SO}(3)$ define the end-effector pose, and
$g,c\in\{0,1\}$ denote the gripper state and collision flag. The observation
\(
o=\{I^v,D^v,\mathbf{K}^v,\mathbf{E}^v\}_{v=1}^{N_v}
\)
contains calibrated multi-view RGB-D images, camera intrinsics, and
camera-to-workspace extrinsics.

StateVLA distinguishes an observation change from a geometric
transformation. Let $o_\nu(\mathsf{s})$ denote a physical state
$\mathsf{s}$ observed under camera configuration $\nu$. Changing $\nu$ may alter visibility and sampling, but should not change the task representation $\mathbf{Z}$ of the policy:
\begin{equation}
    \mathbf{Z}(o_\nu(\mathsf{s}),l)
    \simeq
    \mathbf{Z}(o_{\nu'}(\mathsf{s}),l).
    \label{eq:camera_invariance}
\end{equation}
In contrast, a rigid transformation
$G=(\mathbf{R}_G,\mathbf{t}_G)\in\mathrm{SE}(3)$ acts on a point-supported
feature and an action as
\begin{equation}
\begin{aligned}
    G\!\cdot\!(\mathbf{p},\mathbf{h},\mathbf{U})
    &=
    (\mathbf{R}_G\mathbf{p}+\mathbf{t}_G,\,
     \mathbf{h},\,
     \mathbf{R}_G\mathbf{U}),\\
    G\!\cdot\!a
    &=
    (\mathbf{R}_G\mathbf{x}+\mathbf{t}_G,\,
     \mathbf{R}_G\mathbf{R},\,
     g,c).
\end{aligned}
\label{eq:group_action}
\end{equation}
Equation~\eqref{eq:camera_invariance} expresses invariance to how a fixed
scene is observed, whereas Eq.~\eqref{eq:group_action} expresses equivariance
to a global rigid re-expression of its metric representation. This
representation includes the workspace frame
$\mathbf{E}_w\in\mathrm{SO}(3)$ (gravity and base axes), with
$G\!\cdot\!\mathbf{E}_w=\mathbf{R}_G\mathbf{E}_w$; the equivariance
concerns the choice of coordinates, not scene motion relative to the
robot. When an
individual object moves relative to the rest of the scene, StateVLA
recomputes the local field and cross-object relations from the new
observation rather than treating the change as a global group action.
Keeping these cases separate is central to the state design below.

\subsection{Persistent 3D State Construction}
\label{sec:persistent_state}

As shown in Figure~\ref{fig:framework}, StateVLA constructs a point-supported
state whose semantic features remain attached to metric coordinates
throughout policy inference.

\textbf{Calibrated Feature Lifting.}
PaliGemma produces a visual feature
$\mathbf{f}_{v,\mathbf{u}}$ aligned with image location
$\mathbf{u}=(u_x,u_y)$ in view $v$ and an instruction feature
$\mathbf{q}_l$. With
$\widetilde{\mathbf{u}}=(u_x,u_y,1)^\top$ and
$\mathbf{E}^v=(\mathbf{R}^{cw}_v,\mathbf{t}^{cw}_v)$, a valid depth sample
is unprojected into the common robot workspace:
\begin{equation}
    \mathbf{p}_{v,\mathbf{u}}
    =
    \mathbf{R}^{cw}_v
    \left(
    D^v(\mathbf{u})(\mathbf{K}^v)^{-1}
    \widetilde{\mathbf{u}}
    \right)
    +\mathbf{t}^{cw}_v.
    \label{eq:unprojection}
\end{equation}
Samples assigned to the same local support $\mathcal{O}_i$ are fused as
\begin{equation}
\begin{aligned}
    \mathbf{p}_i
    &=
    \frac{1}{W_i}
    \sum_{(v,\mathbf{u})\in\mathcal{O}_i}
    \omega_{v,\mathbf{u}}\mathbf{p}_{v,\mathbf{u}},\\
    \bar{\mathbf{f}}_i
    &=
    \frac{1}{W_i}
    \sum_{(v,\mathbf{u})\in\mathcal{O}_i}
    \omega_{v,\mathbf{u}}\mathbf{f}_{v,\mathbf{u}},
    \qquad
    W_i=
    \sum_{(v,\mathbf{u})\in\mathcal{O}_i}
    \omega_{v,\mathbf{u}}.
\end{aligned}
\label{eq:feature_lifting}
\end{equation}
The weight $\omega_{v,\mathbf{u}}$ is zero for invalid samples and decays
with the incidence angle; supports also store color and normal
$\mathbf{n}_i$.

\textbf{Typed Hierarchical Geometric Encoding.}
Let $\mathbf{r}_{ij}=\mathbf{p}_j-\mathbf{p}_i$. StateVLA organizes point
features by transformation type: semantic and local-shape information form
scalar channels, while surface directions and relative offsets form vector
channels. A multi-scale encoder aggregates metric neighborhoods as
\begin{equation}
    (\mathbf{h}_i^0,\mathbf{U}_i^0)
    =
    \sum_{s=1}^{S}
    \Phi_s
    \left(
    \left\{
    \bar{\mathbf{f}}_j^{(s-1)},\,
    \|\mathbf{r}_{ij}\|_2,\,
    \widehat{\mathbf{r}}_{ij}
    \right\}_{j\in\mathcal{N}_{r_s}(i)}
    \right),
    \label{eq:typed_geometry}
\end{equation}
where $\bar{\mathbf{f}}_j^{(s-1)}$ denotes the scalar features after the
first $s-1$ scales,
$\mathbf{h}_i^0\in\mathbb{R}^{d_s}$ contains invariant scalars, and
$\mathbf{U}_i^0\in\mathbb{R}^{3\times d_v}$ contains equivariant vectors.
Each $\Phi_s$ computes scalar coefficients only from invariant quantities,
including coordinates in $\mathbf{E}_w$, and constructs vector outputs as
linear combinations of surface normals, relative directions, and the axes of
$\mathbf{E}_w$. It therefore satisfies
\(
\Phi_s(G\!\cdot\!\mathcal{P})
=G\!\cdot\!\Phi_s(\mathcal{P})
\)
for a fixed point support. The resulting lifted state is
\(
\mathcal{P}_0=
\{(\mathbf{p}_i,\mathbf{h}_i^0,\mathbf{U}_i^0)\}_{i=1}^{M}.
\)

\subsection{Transformation-Structured State Encoding}
\label{sec:state_encoding}

StateVLA factorizes the persistent state into exactly two components:
\begin{equation}
    (\mathbf{Z},\mathcal{F})
    =
    \Phi_{\mathrm{state}}(\mathcal{P}_0,\mathbf{q}_l),
    \label{eq:state_factorization}
\end{equation}
where
\(
\mathbf{Z}=\{\mathbf{z}_k\}_{k=1}^{N_z}
\)
denotes task tokens and
\(
\mathcal{F}=
\{(\mathbf{p}_i,\mathbf{h}_i,\mathbf{U}_i)\}_{i=1}^{M}
\)
denotes the geometric field. The encoder also receives the gripper pose
from the calibrated wrist camera and, except on GemBench, the keyframe step
index.

\textbf{Camera-Invariant Task Tokens.} Instruction-conditioned queries cross-attend only to the scalar channels
$\{\mathbf{h}_i\}$. The resulting tokens encode the interaction specified by
the instruction while discarding the global orientation of the geometric
field. Because changes in camera coverage may still alter the fused support,
Eq.~\eqref{eq:camera_invariance} is encouraged by camera-intervention
consistency rather than assumed to hold exactly.

\textbf{SE(3)-Equivariant Geometric Field.}
The field is updated by typed message passing. Its scalar messages depend on
distances, inner products, and coordinates in $\mathbf{E}_w$, while vector
messages are assembled from $\mathbf{U}_i$, $\mathbf{U}_j$,
$\widehat{\mathbf{r}}_{ij}$, and the axes of $\mathbf{E}_w$ using invariant
coefficients. Consequently, under a joint re-expression of the supports and
$\mathbf{E}_w$,
\begin{equation}
\begin{aligned}
    \mathbf{p}_i^G
    &=\mathbf{R}_G\mathbf{p}_i+\mathbf{t}_G,\\
    \mathbf{h}_i^G
    &=\mathbf{h}_i,\qquad
    \mathbf{U}_i^G
    =\mathbf{R}_G\mathbf{U}_i.
\end{aligned}
\label{eq:field_transform}
\end{equation}
This property is guaranteed by the geometric network for fixed point-supported input. Calibrated fusion and finite sampling introduce only discretization effects.

\textbf{Language-Conditioned Relation Readout.}
Relations are not a third state factor. Instead, invariant pair descriptors
are queried from the two state components when required:
\begin{equation}
    \boldsymbol{\rho}
    =
    \Phi_{\mathrm{rel}}
    (\mathbf{Z},\mathcal{F},\mathbf{q}_l).
    \label{eq:relation_readout}
\end{equation}
The descriptors use field scalars, pairwise distances, inner products
between vector features and relative directions, and relative directions
expressed in $\mathbf{E}_w$. Thus, $\boldsymbol{\rho}$ is invariant to a
joint re-expression of the state while retaining the task-relevant spatial
context needed by decoder.

\subsection{Coarse-to-Fine 3D Action Prediction}
\label{sec:action_prediction}

StateVLA predicts actions directly from the factorized 3D state. The coarse
stage identifies \emph{where} to act in the global workspace, and the fine
stage determines \emph{how} to execute the interaction from local geometry.

\textbf{Global Translation Grounding.}
We construct a candidate set
\(
\mathcal{Y}=\{\mathbf{y}_j\}_{j=1}^{N_y}
\)
from surface-supported cells and observed free cells. Surface support is determined by proximity to the fused point cloud, while free cells are carved along calibrated depth rays before measured surfaces. Unknown cells are excluded. This construction permits off-surface approach waypoints without treating unobserved space as free.

For each candidate, an invariant descriptor
$\boldsymbol{\psi}(\mathbf{y}_j)$ pools neighboring scalar features,
point-to-candidate distances, projections of vector features onto
relative directions, offsets expressed in $\mathbf{E}_w$, and the offset to
the gripper. It remains unchanged when the candidate and the state are transformed together. Candidate context and probability are
\begin{equation}
\begin{aligned}
    \boldsymbol{\xi}_j
    &=
    \operatorname{Attn}
    \left(
    \boldsymbol{\psi}(\mathbf{y}_j),
    [\mathbf{Z};\boldsymbol{\rho}]
    \right),\\
    P(j\mid o,l)
    &=
    \operatorname{softmax}_{j}
    \phi_y
    \left(
    [\boldsymbol{\psi}(\mathbf{y}_j);\boldsymbol{\xi}_j]
    \right),\\
    \widehat{\jmath}
    &=
    \operatorname*{arg\,max}_{1\leq j\leq N_y}
    P(j\mid o,l).
\end{aligned}
\label{eq:candidate_score}
\end{equation}
The selected coarse waypoint is $\mathbf{y}_{\widehat{\jmath}}$.

\textbf{Waypoint-Centered Pose Refinement.}
For supports near $\mathbf{y}_{\widehat{\jmath}}$, with offsets
$\boldsymbol{\delta}_i=\mathbf{p}_i-\mathbf{y}_{\widehat{\jmath}}$, a local
typed encoder yields invariant descriptors $\boldsymbol{\zeta}_i$ and
vectors $\mathbf{U}_i$. We define
\begin{equation}
\begin{aligned}
    \alpha_i
    &=
    \operatorname{softmax}_{
    i\in\mathcal{N}_r(\mathbf{y}_{\widehat{\jmath}})
    }
    \phi_\alpha(\boldsymbol{\zeta}_i),\\
    \mathbf{m}_i
    &=
    \mathbf{U}_i
    \boldsymbol{\beta}_x(\boldsymbol{\zeta}_i)
    +
    \widehat{\boldsymbol{\delta}}_i
    \eta_x(\boldsymbol{\zeta}_i)\\
    &\quad
    +
    \mathbf{n}_i
    \nu_x(\boldsymbol{\zeta}_i)
    +
    \mathbf{E}_w
    \boldsymbol{\gamma}_x(\boldsymbol{\zeta}_i),\\
    \widehat{\mathbf{x}}
    &=
    \mathbf{y}_{\widehat{\jmath}}
    +
    \sum_{i\in\mathcal{N}_r(\mathbf{y}_{\widehat{\jmath}})}
    \alpha_i
    \left(
    \boldsymbol{\delta}_i+\mathbf{m}_i
    \right).
\end{aligned}
\label{eq:pose_refinement}
\end{equation}
Here, the coefficients $\boldsymbol{\beta}_x\in\mathbb{R}^{d_v}$,
$\eta_x,\nu_x\in\mathbb{R}$, and $\boldsymbol{\gamma}_x\in\mathbb{R}^{3}$ are
predicted from the invariant descriptor $\boldsymbol{\zeta}_i$. Therefore, the translation hypotheses rotate
consistently with the local geometry, while the coarse waypoint
$\mathbf{y}_{\widehat{\jmath}}$ remains explicitly preserved. At test time,
the sum is restricted to the supports within 2\,cm of the one with the
largest $\alpha_i$. The orientation
is
\(
\widehat{\mathbf{R}}=\mathbf{E}_w
\mathbf{R}_{xyz}(\widehat{\theta}_x,\widehat{\theta}_y,\widehat{\theta}_z)
\),
where each Euler angle is classified autoregressively into 72 bins of
$5^\circ$ from an invariant pooled descriptor, which also predicts $g$ and
$c$.

The complete decoder is transformation-consistent. When the candidate set
and the state, including $\mathbf{E}_w$, are re-expressed jointly, the
candidate scores, $\alpha_i$, and the orientation bins remain unchanged,
whereas $\boldsymbol{\delta}_i$ and $\mathbf{m}_i$ rotate with the scene:
\begin{equation}
    \widehat{\mathbf{x}}^G
    =
    \mathbf{R}_G\widehat{\mathbf{x}}+\mathbf{t}_G,
    \;
    \widehat{\mathbf{R}}^G
    =
    \mathbf{R}_G\widehat{\mathbf{R}},
    \;
    (\widehat g^G,\widehat c^G)
    =
    (\widehat g,\widehat c).
    \label{eq:decoder_equivariance}
\end{equation}
Thus, equivariance is preserved from the geometric field through both
coarse grounding and fine pose prediction, rather than imposed only on an
intermediate representation.

\subsection{Transformation-Structured State Learning}
\label{sec:state_learning}

StateVLA is trained with behavior cloning and three structured auxiliary
objectives:
\begin{equation}
    \mathcal{L}
    =
    \mathcal{L}_{\mathrm{BC}}
    +
    \lambda_{\mathrm{cam}}\mathcal{L}_{\mathrm{cam}}
    +
    \lambda_{\mathrm{rig}}\mathcal{L}_{\mathrm{rig}}
    +
    \lambda_{\mathrm{mgp}}\mathcal{L}_{\mathrm{mgp}},
    \label{eq:total_loss}
\end{equation}
where $\lambda_{\mathrm{cam}}=\lambda_{\mathrm{rig}}=\lambda_{\mathrm{mgp}}=1$. 
Behavior cloning supervises the complete keyframe action, with
cross-entropy on the orientation bins.
$\mathcal{L}_{\mathrm{cam}}$ aligns the task tokens and actions from all
views with those from a random view subset.
$\mathcal{L}_{\mathrm{rig}}$ enforces the transformation rules in
Eqs.~\eqref{eq:field_transform} and~\eqref{eq:decoder_equivariance} under
yaw rotations and translations, and
$\mathcal{L}_{\mathrm{mgp}}$ preserves local geometric information beyond
the demonstrated waypoint.

\begin{table*}[t]
\centering
\small
\setlength{\tabcolsep}{2pt}
\begin{tabular}{lcccccccccc}
\toprule
\textbf{Models}
&
\makecell{\textbf{Avg.}\\\textbf{SR (\%)} $\uparrow$}
&
\makecell{\textbf{Avg.}\\\textbf{Rank} $\downarrow$}
&
\makecell{\textbf{Close}\\\textbf{Jar}}
&
\makecell{\textbf{Drag}\\\textbf{Stick}}
&
\makecell{\textbf{Insert}\\\textbf{Peg}}
&
\makecell{\textbf{Meat off}\\\textbf{Grill}}
&
\makecell{\textbf{Open}\\\textbf{Drawer}}
&
\makecell{\textbf{Place}\\\textbf{Cups}}
&
\makecell{\textbf{Place}\\\textbf{Wine}}
&
\makecell{\textbf{Push}\\\textbf{Buttons}}
\\
\midrule

Image-BC (CNN) 
& 1.3
& 12.33
& 0.0
& 0.0
& 0.0
& 0.0
& 0.0
& 4.0
& 0.0
& 0.0
\\

Image-BC (ViT) 
& 1.3
& 12.67
& 0.0
& 0.0
& 0.0
& 0.0
& 0.0
& 0.0
& 0.0
& 0.0
\\

C2F-ARM-BC
& 20.1
& 11.67
& 24.0
& 24.0
& 4.0
& 20.0
& 20.0
& 0.0
& 8.0
& 72.0
\\

HiveFormer
& 45.3
& 9.78
& 52.0
& 76.0
& 0.0
& \textbf{100.0}
& 52.0
& 0.0
& 80.0
& 84.0
\\

PolarNet
& 46.4
& 9.22
& 36.0
& 92.0
& 4.0
& \textbf{100.0}
& 84.0
& 0.0
& 40.0
& 96.0
\\

PerAct 
& 49.4
& 9.17
& 55.2
& 89.6
& 5.6
& 70.4
& 88.0
& 2.4
& 44.8
& 92.8
\\

Act3D 
& 65.0
& 6.78
& 92.0
& 92.0
& 27.0
& 94.0
& 93.0
& 3.0
& 80.0
& 99.0
\\

RVT
& 62.9
& 7.11
& 52.0
& 99.2
& 11.2
& 88.0
& 71.2
& 4.0
& 91.0
& \textbf{100.0}
\\

3D Diffuser Actor 
& 81.3
& 4.56
& 96.0
& \textbf{100.0}
& 65.6
& 96.8
& 89.6
& 24.0
& 93.6
& 98.4
\\

RVT-2 
& 81.4
& 4.22
& \textbf{100.0}
& 99.0
& 40.0
& 99.0
& 74.0
& 38.0
& \textbf{95.0}
& \textbf{100.0}
\\

BridgeVLA
& 88.2
& 3.22
& \textbf{100.0}
& \textbf{100.0}
& 88.0
& \textbf{100.0}
& \textbf{100.0}
& \textbf{58.4}
& 88.0
& 98.4
\\

ARP 
& 81.6
& 4.44
& 97.6
& 88.0
& 53.2
& 96.0
& 90.4
& 48.0
& 92.0
& \textbf{100.0}
\\

TVVE
& 86.6
& 3.06
& \textbf{100.0}
& \textbf{100.0}
& \textbf{98.0}
& 94.0
& 90.0
& 54.0
& 92.0
& \textbf{100.0}
\\

\rowcolor{oursblue}
\textbf{StateVLA (Ours)}
& \textbf{89.3}
& \textbf{1.78}
& \textbf{100.0}
& \textbf{100.0}
& 72.0
& \textbf{100.0}
& \textbf{100.0}
& 48.0
& 92.0
& \textbf{100.0}
\\

\toprule

\textbf{Models}
&
\makecell{\textbf{Put in}\\\textbf{Cupboard}}
&
\makecell{\textbf{Put in}\\\textbf{Drawer}}
&
\makecell{\textbf{Put in}\\\textbf{Safe}}
&
\makecell{\textbf{Screw}\\\textbf{Bulb}}
&
\makecell{\textbf{Slide}\\\textbf{Block}}
&
\makecell{\textbf{Sort}\\\textbf{Shape}}
&
\makecell{\textbf{Stack}\\\textbf{Blocks}}
&
\makecell{\textbf{Stack}\\\textbf{Cups}}
&
\makecell{\textbf{Sweep to}\\\textbf{Dustpan}}
&
\makecell{\textbf{Turn}\\\textbf{Tap}}
\\
\midrule

Image-BC (CNN) 
& 0.0
& 8.0
& 4.0
& 0.0
& 0.0
& 0.0
& 0.0
& 0.0
& 0.0
& 8.0
\\

Image-BC (ViT) 
& 0.0
& 0.0
& 0.0
& 0.0
& 0.0
& 0.0
& 0.0
& 0.0
& 0.0
& 16.0
\\

C2F-ARM-BC
& 0.0
& 4.0
& 12.0
& 8.0
& 16.0
& 8.0
& 0.0
& 0.0
& 0.0
& 68.0
\\

HiveFormer
& 32.0
& 68.0
& 76.0
& 8.0
& 64.0
& 8.0
& 8.0
& 0.0
& 28.0
& 80.0
\\

PolarNet
& 12.0
& 32.0
& 84.0
& 44.0
& 56.0
& 12.0
& 4.0
& 8.0
& 52.0
& 80.0
\\

PerAct
& 28.0
& 51.2
& 84.0
& 17.6
& 74.0
& 16.8
& 26.4
& 2.4
& 52.0
& 88.0
\\

Act3D 
& 51.0
& 90.0
& 95.0
& 47.0
& 93.0
& 8.0
& 12.0
& 9.0
& 92.0
& 94.0
\\

RVT
& 49.6
& 88.0
& 91.2
& 48.0
& 81.6
& 36.0
& 28.8
& 26.4
& 72.0
& 93.6
\\

3D Diffuser Actor
& \textbf{85.6}
& 96.0
& 97.6
& 82.4
& 97.6
& 44.0
& 68.3
& 47.2
& 84.0
& 99.2
\\

RVT-2
& 66.0
& 96.0
& 96.0
& 88.0
& 92.0
& 35.0
& 80.0
& 69.0
& \textbf{100.0}
& 99.0
\\

BridgeVLA
& 73.6
& 99.2
& 99.2
& 87.2
& 96.0
& 60.8
& 76.8
& \textbf{81.6}
& 87.2
& 92.8
\\

ARP 
& 68.0
& 99.2
& 94.4
& 85.6
& 98.4
& 35.2
& 55.2
& 76.8
& 90.4
& \textbf{100.0}
\\

TVVE
& 74.0
& \textbf{100.0}
& 78.0
& 86.0
& \textbf{100.0}
& 62.0
& 74.0
& 64.0
& 92.0
& \textbf{100.0}
\\

\rowcolor{oursblue}
\textbf{StateVLA (Ours)}
& 84.0
& \textbf{100.0}
& \textbf{100.0}
& \textbf{96.0}
& 92.0
& \textbf{64.0}
& \textbf{88.0}
& 80.0
& 92.0
& \textbf{100.0}
\\

\bottomrule
\end{tabular}
\caption{
\textbf{Results on RLBench.} We report the success rate for 18 RLBench tasks and the average success rate across all the tasks.
}
\label{tab:rlbench_results}
\end{table*}

\begin{table}[t]
\centering
\small
\begin{tabular}{lccccc}
\toprule
\textbf{Method}
&
\textbf{Avg. SR}
&
\textbf{L1}
&
\textbf{L2}
&
\textbf{L3}
&
\textbf{L4}
\\
\midrule

HiveFormer
& 30.4
& 60.3
& 26.1
& 35.1
& 0.0
\\

PolarNet
& 38.4
& 77.7
& 37.1
& 38.5
& 0.1
\\

3D Diffuser Actor
& 44.0
& 91.9
& 43.4
& 37.0
& 0.0
\\

RVT-2
& 44.0
& 89.1
& 51.0
& 36.0
& 0.0
\\

3D-LOTUS
& 45.7
& \textbf{94.3}
& 49.9
& 38.1
& 0.3
\\

3D-LOTUS++
& 48.0
& 68.7
& 64.5
& 41.5
& \textbf{17.4}
\\

BridgeVLA
& 50.0
& 91.1
& 65.0
& 43.8
& 0.0
\\

\rowcolor{oursblue}
\textbf{StateVLA (Ours)}
& \textbf{52.1}
& 92.5
& \textbf{67.0}
& \textbf{45.5}
& 3.4
\\

\bottomrule
\end{tabular}
\caption{\textbf{Performance on the GemBench benchmark.}}
\label{tab:gembench_results}
\end{table}

\begin{table*}[t]
\centering
\small
\setlength{\tabcolsep}{4.5pt}
\begin{tabular}{lcccccccc}
\toprule

\textbf{Models}
&
\makecell{\textbf{Avg.}\\\textbf{SR (\%)} $\uparrow$}
&
\makecell{\textbf{Avg.}\\\textbf{Rank} $\downarrow$}
&
\makecell{\textbf{All}\\\textbf{Perturbations}}
&
\makecell{\textbf{MO-}\\\textbf{COLOR}}
&
\makecell{\textbf{RO-}\\\textbf{COLOR}}
&
\makecell{\textbf{MO-}\\\textbf{TEXTURE}}
&
\makecell{\textbf{RO-}\\\textbf{TEXTURE}}
&
\makecell{\textbf{MO-}\\\textbf{SIZE}}
\\
\midrule

R3M-MLP
& 0.8
& 6.71
& 0.6
& 0.4
& 0.0
& 0.0
& 0.0
& 1.8
\\

MVP-MLP
& 1.6
& 6.00
& 0.8
& 1.2
& 0.0
& 0.4
& 0.0
& 4.44
\\

PerAct
& 27.9
& 4.71
& 7.2
& 24.0
& 29.2
& 28.8
& 17.71
& 35.6
\\

RVT
& 35.4
& 4.29
& 6.4
& 26.0
& 31.3
& 44.8
& 41.1
& 35.3
\\

RVT-2
& 56.7
& 2.93
& 15.6
& 53.0
& 54.6
& 59.7
& 56.7
& 60.9
\\

BridgeVLA
& 64.0
& 2.00
& 18.7
& 60.5
& 63.8
& 63.5
& \textbf{68.4}
& 69.3
\\

\rowcolor{oursblue}
\textbf{StateVLA (Ours)}
& \textbf{71.0}
& \textbf{1.07}
& \textbf{42.6}
& \textbf{75.4}
& \textbf{70.2}
& \textbf{72.4}
& 63.4
& \textbf{73.2}
\\

\toprule

\textbf{Models}
&
\makecell{\textbf{RO-}\\\textbf{SIZE}}
&
\makecell{\textbf{Light}\\\textbf{Color}}
&
\makecell{\textbf{Table}\\\textbf{Color}}
&
\makecell{\textbf{Table}\\\textbf{Texture}}
&
\textbf{Distractor}
&
\makecell{\textbf{Background}\\\textbf{Texture}}
&
\textbf{RLBench}
&
\makecell{\textbf{Camera}\\\textbf{Pose}}
\\
\midrule

R3M-MLP
& 0.0
& 1.0
& 1.4
& 0.2
& 1.6
& 1.2
& 2.0
& 0.8
\\

MVP-MLP
& 0.0
& 1.6
& 1.6
& 1.0
& 3.8
& 2.2
& 2.0
& 2.6
\\

PerAct
& 29.3
& 29.1
& 30.4
& 23.2
& 27.1
& 33.5
& 39.4
& 36.3
\\

RVT
& 40.5
& 34.0
& 30.0
& 45.2
& 18.8
& 46.4
& 53.4
& 42.2
\\

RVT-2
& 53.4
& 58.0
& 62.6
& 56.6
& 60.8
& 68.7
& 68.8
& 64.4
\\

BridgeVLA
& 61.7
& 69.7
& 75.7
& 71.3
& 51.8
& 74.8
& 73.1
& 73.8
\\

\rowcolor{oursblue}
\textbf{StateVLA (Ours)}
& \textbf{67.5}
& \textbf{75.0}
& \textbf{76.0}
& \textbf{75.6}
& \textbf{72.2}
& \textbf{78.0}
& \textbf{77.6}
& \textbf{75.0}
\\

\bottomrule
\end{tabular}
\caption{
\textbf{Results on the COLOSSEUM Benchmark.}
The table presents performance across 14 generalization scenarios.
}
\label{tab:colosseum_results}
\end{table*}

\section{Experiments}
\label{sec:experiments}
\subsection{Experimental Setup}
\label{sec:experimental_setup}

We evaluate StateVLA on three widely-used simulation benchmarks. RLBench~\cite{james2020rlbench} contains 18 Franka Panda manipulation tasks, each providing 100 expert demonstrations and observations from four calibrated RGB-D cameras. COLOSSEUM~\cite{pumacay2024colosseum} extends this setting with 14 distribution shifts that test robustness to changes in scene composition, visual appearance, and camera viewpoint. GemBench~\cite{garcia2025gembench} evaluates compositional generalization using 16 training tasks and 44 held-out tasks constructed from seven reusable action primitives. Its four difficulty levels progressively increase the demands on primitive reuse, task composition, and long-horizon execution. Following established evaluation protocols~\cite{li2025bridgevla,goyal2024rvt2}, we report mean success rate (SR) and mean rank on RLBench and COLOSSEUM. For GemBench, we follow the official protocol and report mean SR over the held-out tasks.

\textbf{Implementation Details.}
StateVLA uses PaliGemma-3B~\cite{beyer2024paligemma} initialized from BridgeVLA's pre-trained weights~\cite{li2025bridgevla}; its heatmap head provides an additional support feature. SigLIP and the token embeddings are frozen; the Gemma layers and the state modules are trained with AdamW for 20,000 steps (8,050 on GemBench) with batch size 160, learning rates of $8\times10^{-5}$ (backbone) and $2\times10^{-4}$ (state modules), 500 warm-up steps, and cosine decay. The coarse action decoder operates on a default candidate grid of $16^3$ cells. At test time, a keyframe repeating the current gripper pose is replaced by the best waypoint at least 12\,cm away. Training uses eight A800 or four H100 GPUs.

\textbf{Baselines.}
On RLBench, we compare StateVLA with image-, voxel-, and transformer-based policies, including Image-BC~\cite{james2020rlbench,shridhar2022peract}, C2F-ARM-BC~\cite{james2022coarse,shridhar2022peract}, HiveFormer~\cite{guhur2023hiveformer}, and PerAct~\cite{shridhar2022peract}. We also include explicit 3D policies---PolarNet~\cite{chen2023polarnet}, Act3D~\cite{gervet2023act3d}, and 3D Diffuser Actor~\cite{ke2024diffuseractor}---as well as re-rendering-based methods RVT~\cite{goyal2023rvt}, RVT-2~\cite{goyal2024rvt2}, and BridgeVLA~\cite{li2025bridgevla}. Recent competitive methods ARP~\cite{zhang2025arp} and TVVE~\cite{bai2026tvve} are included for further comparison. On COLOSSEUM, we additionally evaluate against R3M-MLP~\cite{nair2023r3m} and MVP-MLP~\cite{radosavovic2023mvp}. On GemBench, we compare with 3D-LOTUS and 3D-LOTUS++~\cite{garcia2025gembench}.

\subsection{Main Results}
\label{sec:main_results}
\textbf{Results on RLBench.}
As shown in Table~\ref{tab:rlbench_results}, StateVLA achieves the highest average SR of 89.3\% and the best average rank of 1.78 across 18 tasks. It outperforms BridgeVLA, the strongest prior method in average SR, by 1.1 percentage points and achieves or matches the best result on 11 tasks. The largest gains over BridgeVLA are on \emph{Stack Blocks} (76.8\% to 88.0\%) and \emph{Put in Cupboard} (73.6\% to 84.0\%). However, StateVLA trails BridgeVLA on \emph{Insert Peg} (72.0\% vs. 88.0\%) and \emph{Place Cups} (48.0\% vs. 58.4\%), suggesting that precise insertion and cup placement remain challenging.

\textbf{Results on GemBench.}
Table~\ref{tab:gembench_results} shows that StateVLA achieves the highest average SR of 52.1\%, exceeding BridgeVLA by 2.1 percentage points. StateVLA performs particularly well at the intermediate generalization levels, obtaining the best results on L2 and L3 with SRs of 67.0\% and 45.5\%, respectively. These levels require learned primitives to be recombined or transferred to unseen articulated objects, highlighting the value of persistent geometric grounding for novel contact configurations. StateVLA also improves L4 over BridgeVLA from 0.0\% to 3.4\%, but remains below 3D-LOTUS++ at 17.4\%. This gap indicates that long-horizon composition remains challenging for a keyframe policy without explicit subgoal decomposition.

\textbf{Results on COLOSSEUM.}
As reported in Table~\ref{tab:colosseum_results}, StateVLA achieves the highest average SR of 71.0\% and the best average rank of 1.07, improving over BridgeVLA by 7.0 percentage points in average SR. StateVLA ranks first in 13 of the 14 evaluation conditions. The gain is largest in the all-perturbation setting, from 18.7\% to 42.6\%; the distractor setting improves from 60.8\% to 72.2\%, and camera-pose performance from 73.8\% to 75.0\%. The consistent gains across viewpoint and appearance changes support the effectiveness of separating camera-invariant task semantics from transformation-consistent scene geometry.

\begin{figure}[t]
    \centering
    \includegraphics[width=0.77\columnwidth,height=145.0592bp]{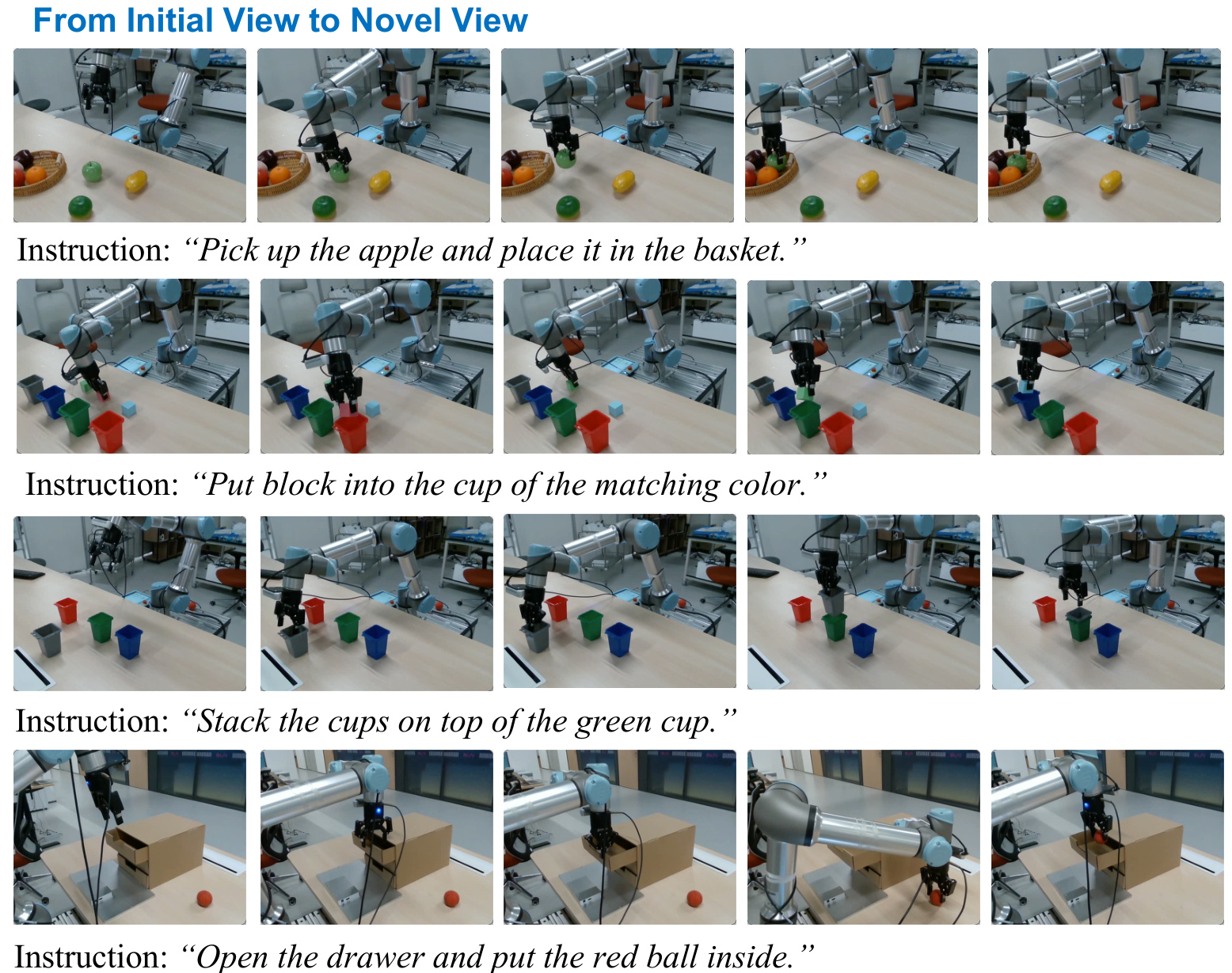}
    \caption{\textbf{Real-world manipulation results of StateVLA.}}
    \label{fig:real_robot}
\end{figure}

\textbf{Real-Robot Analysis.}
To evaluate the real-world performance of StateVLA, we conduct manipulation experiments on a UR5e robot equipped with a Robotiq 2F-85 gripper and two Intel RealSense D435i RGB-D cameras. Scenarios involve viewpoint changes, cluttered scenes, object matching, stacking, and articulated-object interaction. As shown in Figure~\ref{fig:real_robot}, these tasks require the policy to preserve task identity while reasoning about metric positions, object--object relations, contact surfaces, and collision-free motions. StateVLA consistently completes the tasks despite substantial changes between the initial and execution viewpoints. Its persistent 3D state associates pretrained semantic features with metric scene geometry, while camera-invariant task tokens maintain the intended target and task phase across observations. The $\mathrm{SE}(3)$-structured geometric field provides stable spatial cues for precise manipulation. These results demonstrate that StateVLA transfers effectively to real-world environments under diverse geometric configurations.

\begin{table}[t]
    \centering
    \small
    \setlength{\tabcolsep}{3pt}
    \begin{tabular}{lccc}
        \toprule
        Variant & RLBench & COLO-Cam & GemBench \\
        \midrule
        Rendering-only & 86.2 & 71.8 & 50.0 \\
        \makecell[l]{+ Persistent 3D State\\\quad (Entangled)}
        & 87.0 & 72.6 & 50.6 \\
        + State Factorization & 87.6 & 74.2 & 51.0 \\
        + $\mathrm{SE}(3)$-Equivariant Field & 88.8 & 74.6 & 51.9 \\
        Full StateVLA & \textbf{89.3} & \textbf{75.0} & \textbf{52.1} \\
        \bottomrule
    \end{tabular}
    \caption{\textbf{Core design ablation.}
    Each row adds one design choice. We report success rates (\%) on RLBench,
    COLOSSEUM camera-pose perturbations (COLO-Cam), and GemBench.}
    \label{tab:state_ablation_compact}
\end{table}

\textbf{Core Design Ablation.} Table~\ref{tab:state_ablation_compact} shows how each design choice affects success rates on RLBench, COLO-Cam, and GemBench, respectively. Replacing rendering-only reasoning with an entangled persistent 3D state improves success rates by 0.8, 0.8, and 0.6 percentage points. State factorization adds 0.6, 1.6, and 0.4 points, with the largest gain under camera-pose perturbations. The $\mathrm{SE}(3)$-equivariant field contributes a further 1.2, 0.4, and 0.9 points, yielding the largest gains on RLBench and GemBench among the four additions. Coarse-to-fine decoding adds 0.5, 0.4, and 0.2 points. Full StateVLA reaches 89.3\%, 75.0\%, and 52.1\%, surpassing the rendering-only baseline by 3.1, 3.2, and 2.1 percentage points.
\section{Conclusion}

In this paper, we identify the geometry bottleneck in existing 3D VLAs: although point clouds enter the policy pipeline, their metric structure often becomes inaccessible once reasoning shifts to rendered image tokens. To address this limitation, we propose StateVLA, a geometry-grounded vision-language-action framework that preserves a persistent 3D state from calibrated RGB-D sensing through action prediction. StateVLA lifts pretrained vision-language features onto a fused metric point cloud and factorizes the resulting state into camera-invariant task tokens and an $\mathrm{SE}(3)$-equivariant geometric field. A coarse-to-fine point-action decoder then grounds targets in the global metric workspace and refines end-effector poses from local geometry. Experiments across three simulation benchmarks and real-robot manipulation establish new state-of-the-art performance, demonstrating the effectiveness of the proposed StateVLA.

\section*{Acknowledgments}
This study is supported by National Natural Science Foundation of China (Grant No. 62402143); Guangdong Basic and Applied Basic Research Foundation (Grant No. 2024A1515011490); Guangdong Key-Area Research and Development Foundation (Grant No. 2026B0101090001); Shenzhen Science and Technology Program (KQTD20240729102207002); Shandong Provincial Key Research and Development Program (Competitive Innovation Platform) (Grant No. 2026CXPT271).

\renewcommand{\bibfont}{\small}
\bibliography{aaai2027}

\end{document}